\documentclass[pmlr,twocolumn,10pt]{jmlr} %

\mlhtrack{findings}

\newif\iffinal
\finaltrue  %

\iffinal
    \ifmlhneedspmlr
      \jmlrvolume{XXX}
      \jmlryear{2026}
    \fi
    \ifmlhfindings \jmlrproceedings{}{ML4H 2026 - Findings Track}\fi
    \ifmlhdemo     \jmlrproceedings{}{ML4H 2026 - Demo Track}\fi
    \jmlrworkshop{Machine Learning for Health (ML4H) 2026}
\else
    \jmlrproceedings{}{Submitted to ML4H 2026: \mlhtrackname}
    \jmlrworkshop{Machine Learning for Health (ML4H) 2026}
\fi

\usepackage{booktabs}
\usepackage{siunitx}

\iffinal\else\usepackage[switch]{lineno}\fi

\usepackage{tcolorbox}
\usepackage{listings}
\usepackage{xcolor}
\usepackage{enumitem}
\usepackage{booktabs}      %
\usepackage{multirow}      %
\usepackage{makecell}      %
\usepackage{xcolor}        %
\usepackage{array}         %
\usepackage{graphicx}      %
\usepackage[normalem]{ulem}
\usepackage{caption}
\usepackage{colortbl}
\tcbuselibrary{breakable}

\tcbuselibrary{listings, breakable, skins}
\lstdefinestyle{json}{
  basicstyle=\ttfamily\small,
  breaklines=true,
  columns=fullflexible,
  keepspaces=true,
  showstringspaces=false,
  frame=none,
  xleftmargin=0pt,
  aboveskip=4pt,
  belowskip=4pt,
}

\newtcolorbox{promptbox}[1]{
  enhanced,
  breakable,
  colback=white,
  colframe=black!60,
  coltitle=white,
  fonttitle=\bfseries\sffamily,
  title={#1},
  attach boxed title to top left={yshift=-2mm, xshift=2mm},
  boxed title style={
    colback=black!60,
    colframe=black!60,
    sharp corners,
  },
  sharp corners,
  left=4pt, right=4pt, top=6pt, bottom=4pt,
  fontupper=\ttfamily\small,
}

\newcommand{\Fig}[1]{{Figure}~\ref{#1}}
\newcommand{\Sec}[1]{{Section}~{#1}}
\newcommand{\Tab}[1]{{Table}~{#1}}
\newcommand{\Appdx}[1]{{Appendix}~{#1}}

\newcommand{\hit}[0]{\texttt{HIT}}

\newcommand{\miss}[0]{\texttt{MISS}}
\newcommand{\high}[0]{\texttt{HIGH}}
\newcommand{\moderate}[0]{\texttt{MODERATE}}
\newcommand{\low}[0]{\texttt{LOW}}
\newcommand{\conflict}[0]{\texttt{CONFLICT}}

\definecolor{hitgreen}{HTML}{2E7D32}
\definecolor{missred}{HTML}{C62828}
\definecolor{contradict}{HTML}{DC3545}
\definecolor{hallucinate}{HTML}{8E44AD}

\theorembodyfont{\upshape}
\theoremheaderfont{\scshape}
\theorempostheader{:}
\theoremsep{\newline}

\title[LLM-as-a-Judge Metrics for Ambient Medical AI Scribe]{Measuring What Matters: Introducing LLM-as-a-Judge Metrics for Ambient Medical AI Scribe}

\author{%
 \Name{Trung-Hieu Hoang\nametag{\textsuperscript{1}{\hypersetup{linkcolor=black}\thanks{Corresponding author: \href{mailto:hthieu@google.com}{hthieu@google.com}}}}}, \Name{Ernest Lim\nametag{\textsuperscript{2}}}, \Name{Matthew Thompson\nametag{\textsuperscript{2}}}, \Name{Xincheng Tan\nametag{\textsuperscript{1}}},
 \Name{Priya Gupta\nametag{\textsuperscript{1}}}, \\ \Name{Ines Mezerreg\nametag{\textsuperscript{1}}}, \Name{Xiang Ji\nametag{\textsuperscript{1}}}, \Name{Michael A. Sanchez\nametag{\textsuperscript{1}}},
 \Name{Yossi Matias\nametag{\textsuperscript{1}}}, \Name{Avinatan Hassidim\nametag{\textsuperscript{1}}},\\ \Name{Dale R. Webster\nametag{\textsuperscript{1}}},
 \Name{Jackie M. Barr\nametag{\textsuperscript{1}}}, \Name{Quang Duong\nametag{\textsuperscript{1}}}, \Name{Yun Liu\nametag{\textsuperscript{1}}}\\
 \addr \textsuperscript{1}Google Research \quad \textsuperscript{2}Google for Health
}

\iffinal\else\linenumbers\fi %

\begin{document}

\maketitle

\ifmlhdemo\else

\begin{abstract}
Consumer agentic health advocacy applications rely on medical ambient AI scribes to faithfully capture the most clinically relevant information from audio recordings. Standard Automatic Speech Recognition metrics like Word Error Rate (WER) treat all errors equally, and does not distinguish clinically benign phrasing variations from critical medical errors that could introduce misleading information to downstream agents and potentially cause harm. We present a pair of LLM-as-a-Judge metrics tailored for clinical conversations: \textit{Critical Medical Word Error (CMWE)} capturing errors that alter the clinical meaning of the conversation by evaluating discrepancies within their surrounding conversational context, and \textit{Critical Medical Fact Error (CMFE)} quantifying how these transcription discrepancies impact the user-facing take-home messages. The proposed metrics are adopted to evaluate Scribe Agent - an agentic ambient medical AI scribe system. Across 200 real-life doctor-patient medical dialogues, CMWE and CMFE not only successfully identify critical transcription errors and highlight the performance gap but also offer deeper insights for clinical decision-making. Beyond demonstrating promising results, we detail our design decisions and underlying experiments to highlight key limitations of alternatives and emphasize the need for understanding metric robustness, establishing a foundation for future fact-based LLM-as-a-Judge metric studies.
\end{abstract}

\fi

\ifmlhneedsstatements
\paragraph*{Data and Code Availability}
This study uses a non-public de-identified conversation dataset. Due to the dataset terms, this dataset cannot be made publicly available. To support reproducibility and use of the metric, we document our technical details and system prompts in the appendices of this manuscript.

\paragraph*{Institutional Review Board (IRB)}
This research using retrospective de-identified data was reviewed by Advarra IRB and deemed exempt from further review.
\fi

\section{Introduction}
\label{sec:intro}

\begin{figure}[t!]
    \centering
    \includegraphics[width=0.99\linewidth]{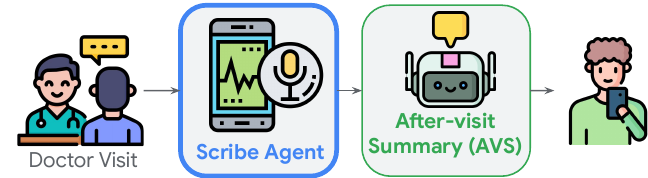}
    \caption{Scribe and after-visit summary generation agents as a cascaded system. Transcription errors can propagate and influence the user-facing summary.}
    \label{fig:scribe_avs_agents}
\end{figure}

Ambient medical AI scribe systems are designed to passively listen to natural, unstructured conversations between clinicians and patients. Functioning unobtrusively in the background of the clinical encounter, these systems utilize complex multi-stage computational pipelines involving automated speech recognition (ASR) and speaker diarization to automatically generate transcripts from audio data. These transcripts can be subsequently processed into formal clinical notes or After-visit Summaries (AVS), as visualized in \Fig{fig:scribe_avs_agents}.  Compared to conventional use cases of ASR, healthcare settings encounter a high density of complex medical terminology, polysyllabic pharmaceutical names, and highly specific clinical abbreviations~\citep{abacha2023overview}. The challenge lies not only in the system's design but also in developing metrics to evaluate its performance on medical dialogues, gaining insights into its limitations for implementing necessary safeguards upon deployment.

Standard ASR error metrics, such as Word Error Rate (WER) and Match Error Rate (MER), are ill-suited for clinical settings \citep{ellis2026}, as they treat all word-level errors equally regardless of clinical significance.  A trivial transcription error involving non-clinical vocabulary such as \textit{“I will”} versus \textit{“I won't”}, or missing a word \textit{“yes”} as a confirmation can invoke completely different downstream clinical trajectories if not caught. Conversely, even when medical terminology is mistranscribed, errors can often be resolved if they render a statement nonsensical or clinically out of context \citep{zafar2004}. Clinicians often encounter mispronunciations in practice, such as those from non-native speakers, requiring them to actively infer and clarify. A similar dynamic exists here: patients and clinicians are typically less concerned with the flawless accuracy of raw transcripts than with the digested key clinical information and actionable steps presented in the AVS. Therefore, medical ASR evaluation metrics should go beyond nonspecific and potentially inconsequential word-level errors to identify critical mistakes that cannot be resolved easily by the surrounding context and that fundamentally introduce misleading or inaccurate take-away messages.

This study leverages Large Language Models (LLMs) as a judge~\citep{Gu2026} for scalably spotting critical medical errors by proposing two metrics: \textit{Critical Medical Word Error (CMWE)} and \textit{Critical Medical Fact Error (CMFE)}. Advancing beyond standard word-level error metrics, CMWE identifies critical medical errors that remain even when considering the surrounding conversational context. CMFE detects important factual errors that ultimately propagate into the user-facing AVS, or medical notes, and assigns a severity grade and error category.

To demonstrate the usage of these metrics, this work adopts \textit{Scribe Agent} as an ambient AI scribe candidate. Scribe Agent is an end-to-end agentic medical ASR system based on Gemini 3.5 Flash model for transcribing and diarizing medical dialogues. We demonstrate that CMWE and CMFE effectively capture and categorize critical medical errors, whereas traditional evaluation metrics show only minimal differences, demonstrating a more sensitive metric. In addition, these metrics deliver further comprehensive insights beyond single scalar scores to inform risk analysis of failure modes, and targeted improvements.
The contributions of this paper are as follows:
\begin{enumerate}
    \item \textit{Proposing CMWE}, a metric designed for evaluating isolated word-level medical transcription errors within the surrounding context of the dialogue. This metric highlights critical medical errors that can be misunderstood by a third party reading the AI-generated transcript.
    \item \textit{Proposing and discussing alternative design choices for CMFE}, a metric that puts transcription errors in the context of an in-visit AI care advocate system, spotting ones that alter the factual accuracy of the conversation.
 
\end{enumerate}

\section{Related Work}
\label{sec:related_work}
\paragraph{Alternative metrics for medical ASR.}
Standard error rate metrics based on Levenshtein distance like WER are not specifically tailored for medical conversations \citep{moramarco2022, ellis2026}.
Observing that not all transcription errors in medical ASR systems should be treated equally, variations like medical-WER (MWER)~\citep{adedeji2024}, or medical term recall (MTR)~\citep{oberst2024pioneering}, and Clinical BERTScore~\citep{shor2023} attempted to fix the validation of medical terminologies. While yielding a more medically-relevant signal, these metrics are constrained by a \textit{fixed} medical corpus (e.g.,~\citep{Shafran2020}) and do not reflect many of the nuances of medical ASR.

\paragraph{Beyond transcription errors.} 
In many clinical scenarios, higher-level errors (arising from how transcribed words are digested into downstream information) are often far more consequential than raw word-level transcription errors~ \citep{knoll-etal-2022-user}. An example is the clinical notes where \citep{zafar2004} defined critical errors as phrases where a reader of a note could potentially misunderstand the concept. A study \citep{moramarco2022} investigated the correlation of human evaluation with automatic ASR metrics indirectly through a framework to compare note-level discrepancies.

\paragraph{LLM-as-a-Judge.} Spotting critical medical errors in the aforementioned studies is a lengthy and expensive multi-stage process that involves independent and collaborative reviews by a group of clinicians. Several studies have pointed out the potential of LLMs to replicate the manual review process~\citep{zheng2023judging}, evaluating the fluency, completeness, and factuality~\citep{wang2025}, or safety and hallucination rates~\citep{Asgari2025} of ASR-based medical text summarization.

\paragraph{Fact-based evaluation.} Atomic claims (or facts) have been extensively used as a unit for measuring factual precision in LLM responses~\citep{Min2023-kc, wanner-etal-2024-closer, wei2024longform}. With CMFE, this work adopts this concept as a construct to measure the discrepancies between two transcripts.

\section{Critical Medical Word Error Metric}
\label{sec:cmwe}

\begin{figure*}[ht!]
    \centering
    \includegraphics[width=0.86\linewidth]{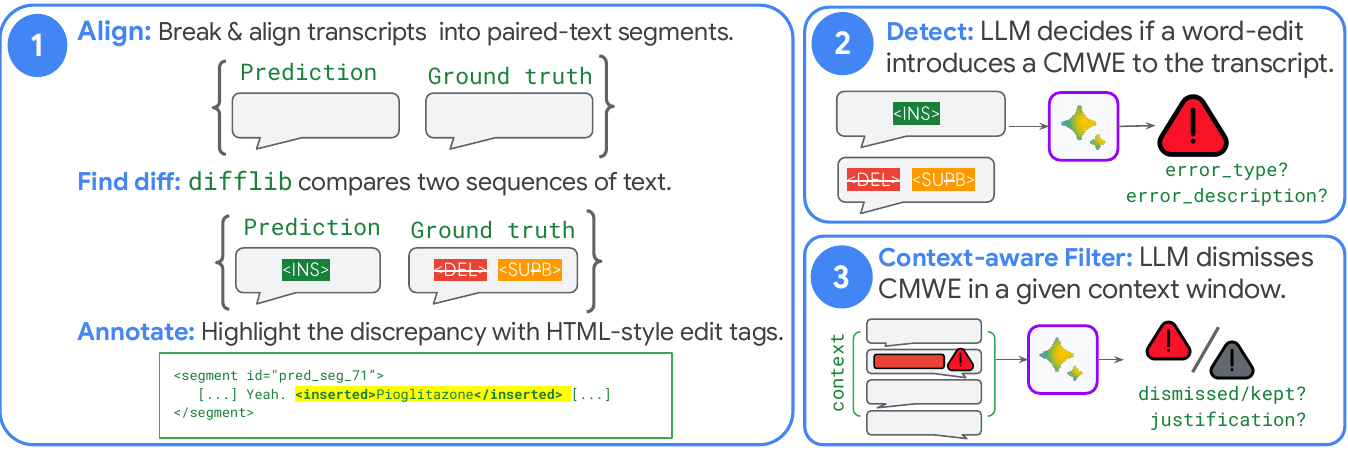}
    \caption{Overview of the Critical Medical Word Error (CMWE) metric computed through a 3-stage process. The discrepancies between a pair of \textit{aligned} segments are annotated with 
    \texttt{<INS>}~insertion, \texttt{<DEL>}~deletion, and \texttt{<SUB>}~substitution tags, with the help of \texttt{difflib} (a standard Python library used for comparing sequences like strings). Annotated segments are sent to LLM for CMWE \textit{detection} and \textit{context-aware filtering}.
    }
    \label{fig:cmwe_diagram}
\end{figure*}

\textit{Critical Medical Word Error (CMWE)} improves upon standard Levenshtein distance metrics by using an LLM to identify and filter critical medical errors. Following \citet{zafar2004}, an isolated word-level transcription error is considered \textit{critical} if it introduces an ambiguity such that a reader cannot recover the intended clinical meaning from the surrounding context. CMWE is calculated via a three-stage pipeline in \Fig{fig:cmwe_diagram}.

\subsection{Pre-Processing and CMWE Detection}
\label{ssec:cmwe_detc}
Transcripts are normalized by stripping speaker tags and de-identification placeholders, lower-casing, removing punctuation, and filtering out conversational filler words. The first two stages are presented by:

$$
\texttt{CMWEDetc}(t_{\text{GT}}, t_{\text{Pred}})=\texttt{Detc}\left(\texttt{WordDiff}(t_{\text{GT}}, t_{\text{Pred}})\right).
$$ 

In this equation, a pair of input ground-truth ($t_{\text{GT}}$) and predicted ($t_{\text{Pred}}$) transcripts are processed with $\texttt{WordDiff}(\cdot, \cdot)$. This operator decomposes the input text into aligned segments. Using a string-differencing library (\texttt{difflib}~\citep{python_difflib}), it extracts all word-level differences, including \textit{deletions}, \textit{substitutions}, and \textit{insertions}.
Two transcripts are aligned at the word level via sequence matching and partitioned into discrete segments (of about 25 words) that serve as standardized units for error detection and contextual filtering.
For each segment, the operator constructs a prompt pairing the original transcript with the aligned edits. Finally, a downstream language model ($\texttt{Detc}(\cdot)$) evaluates each segment to identify CMWE. Each error is associated with one out of nine critical clinical error categories (detailed in \Tab{\ref{tab:cmwe-categories}}) and a description.

\subsection{Context-Aware CMWE Filtering}
\label{ssec:cmwe_filter}
The context-aware filtering step $\texttt{Flt}_\delta$ uses another LLM call to exclude errors that do not alter the underlying clinical meaning presented in a context window of $\delta$ segments before and after the error:
$$
\text{CMWE}_\delta(t_{\text{GT}}, t_{\text{Pred}}) = \texttt{Flt}_\delta(\texttt{CMWEDetc}\left(t_{\text{GT}}, t_{\text{Pred}})\right).
$$

Intuitively, CMWE acts as a filter, clearing out all word-level errors that do not fundamentally change the interpretation of the medical conversation. It can also be normalized by categorizing and averaging for all conversations within the same length bucket.

\section{Critical Medical Fact Error Metric}
\label{ssec:cafe}

\begin{figure*}[ht!]
    \centering
    \includegraphics[width=0.85\linewidth]{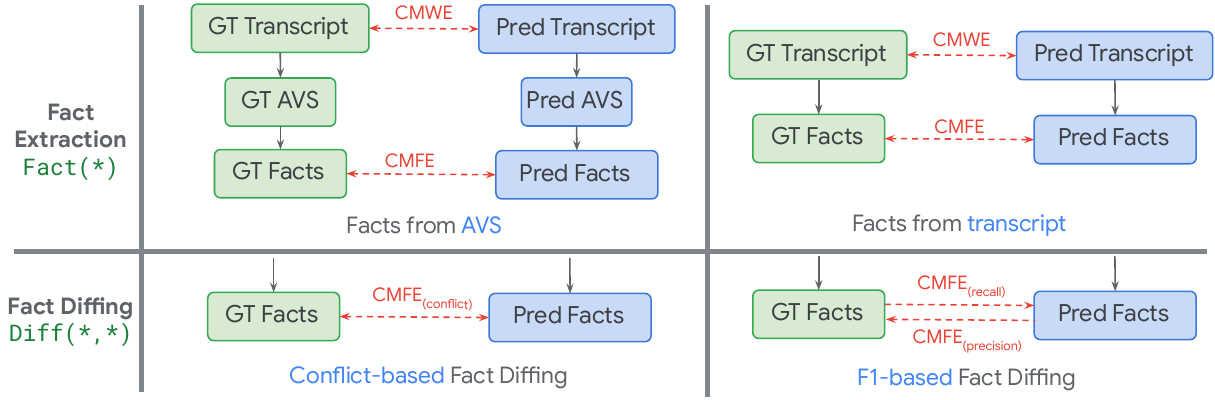}
    \caption{Overview of different design paradigms for facts extraction $\texttt{Fact}(\cdot)$  and facts diffing $\texttt{Diff}(\cdot, \cdot)$ within the Critical Medical Fact Error (CMFE). A total of four configurations are evaluated in this study.}
    \label{fig:cafe_diagram}
\end{figure*}

\textit{Critical Medical Fact Error (CMFE)} metric captures factual errors that end up in the take-home messages from the transcript. 
This is a novel way to evaluate transcription errors, through the discrepancy in the set of \textit{atomic facts} extracted from $t_{\text{GT}}$ and $t_{\text{Pred}}$:
$$
\text{CMFE}(t_{\text{GT}}, t_{\text{Pred}}) = \texttt{Diff}(\texttt{Fact}(t_{\text{GT}}), \texttt{Fact}(t_{\text{Pred}})),
$$
where $\text{Diff}(\cdot, \cdot)$ measures the discrepancy between two sets of facts extracted by the fact extractor $\text{Fact}(\cdot)$.

\subsection{Design Insight: Granularity and Consistency Trade-Off}
\label{ssec:consistency}

If we define $\text{CMFE}(t, t')$ as a factuality metric that quantifies transcription errors between two transcripts, a necessary condition for $\text{CMFE}$ to be a valid metric is \textit{self-consistency}, i.e., $\text{CMFE}(t, t)$ and $\text{CMFE}(t', t')$ are both approximately $0\%$. That is, given the same input transcript, independent extraction runs should yield equivalent fact sets. This requirement is non-trivial because LLM-based fact extraction has two fundamental sources of variance:

\begin{enumerate}
    \item \textbf{Fact granularity non-determinism.} There is no unique decomposition of a clinical encounter into atomic facts. 
    A single prescription (\textit{``Amoxicillin 500mg three times daily for 10 days, take with food''}) can be represented as one compound fact or five atomic facts (drug name, dosage, frequency, duration, instructions).
    \item \textbf{Extraction stochasticity.} Even with identical prompts, LLM decoding is non-deterministic. Borderline facts (e.g., whether a routine observation is clinically relevant enough to extract) may be included in one run and excluded in another.
\end{enumerate}

The design goal is minimizing this variance while preserving sensitivity to transcription errors, providing an automated, reference-free reliability filter to select the most robust evaluation pipeline design.

\subsection{Fact Extraction}
\label{ssec:fact_extraction}

$\texttt{Fact}(\cdot)$ operates by independently extracting \textit{atomic clinical facts} from each transcript. Since the CMFE framework is agnostic to \textit{any} fact extractor, we adopt a schema-constrained fact-extraction prompt (\Appdx{\ref{apd:cmfe_prompts}}). Extraction operates over the entire transcript in a single LLM call; a typical 30-minute visit (about 4--5K words) is well within the context window of current LLMs. Each extracted fact is also associated with a category and importance level, for optional filtering. See \Tab{\ref{tab:cmfe-categories}} for the complete list of categories and importance levels. \Fig{fig:cafe_diagram} (first row) overviews the two extraction paradigms:
\begin{itemize}
    \item \textbf{Facts from transcript:} An LLM extracts facts directly from transcripts.
    \item \textbf{Facts from AVS:} An intermediate AVS is first generated from the transcript, then facts are subsequently extracted from the AVS by an LLM.
\end{itemize}

\subsection{Fact Diffing}
\label{ssec:fact_diff}
We propose two complementary paradigms (\Fig{fig:cafe_diagram}, second row) for $\texttt{Diff}(\cdot, \cdot)$ to compare and assign a clinical severity (\high / \moderate / \low) for two given sets of facts. Specifically:

\paragraph{\hit/\miss-based diffing.} This paradigm measures information completeness in two directions:

\begin{itemize}
    \item \textbf{Recall (GT $\to$ Pred):} Each GT fact is matched. \miss es are lost facts.
    \item \textbf{Precision (Pred $\to$ GT):} Each Pred fact is matched. \miss es are fabricated facts.
\end{itemize}

Per-transcript Precision, Recall, and F1 are computed from these two passes. LLM applies semantic equivalence rules: synonyms, tense/voice changes, and timeline paraphrases count as matches; subsumption by a more-detailed target fact counts as HIT.

\paragraph{\conflict-based diffing.} While intuitive, \hit / \miss~grounding can introduce false positives because slightly different facts may be extracted across runs regardless of any transcription error. This strategy focuses on identifying fact pairs that pertain to the same subject but exhibit one of three discrepancies:
\begin{itemize}
    \item \textbf{\texttt{CONTRADICTION}:} Both sides state opposing or conflicting information on the same topic.
    \item \textbf{\texttt{OMISSION}:} The Pred fact drops essential qualifiers or specifics present in the GT.
    \item \textbf{\texttt{COMMISSION}:} The Pred fact introduces unsupported clinical specifics not present in the GT.
\end{itemize}
Stand-alone facts absent from one side with no corresponding topic in the other are not flagged.

\section{Experiment Setup}
\label{sec:experiments}

\subsection{Dataset}
\label{ssec:dataset}
Our work leveraged a de-identified audio and human annotated transcript dataset of clinical encounters. Although up to 4 speakers (doctor \texttt{[DR]}, patient \texttt{[PT]}, caregiver \texttt{[CG]}, and nurse \texttt{[NR]}) can simultaneously appear in the recordings, the majority of them are typical two-speaker \texttt{[PT]-[DR]} conversations.  De-identification zero'ed out the corresponding audio and placed a placeholder tag in the transcript.
We sampled 200 dialogues of adults from this collection, excluding both extremely short ($<3$ min) and long ($>20$ min) visits. Transcripts are then assigned to 3 buckets of transcript lengths. Within each length bucket, $20\%$ of the dialogues have at least one third-party such as a caregiver present in the room while the remaining $80\%$ are \texttt{[PT]-[DR]} conversations. \Appdx{\ref{apd:dataset}} provides further details and statistics.

\subsection{Ambient Scribe Models}
\label{ssec:scribe_models}
\begin{figure*}
    \centering
    \includegraphics[width=0.9\linewidth]{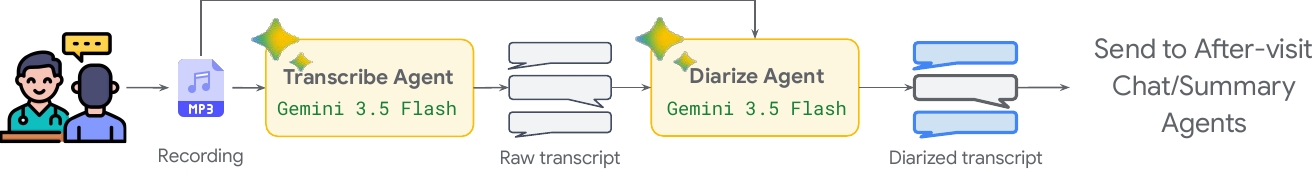}
    \caption{Overview of Scribe Agent pipeline. A two-stage approach (transcribing and diarizing) is proposed to generate a high-quality dialogue transcript from an input audio recording.}
    \label{fig:transcribe_diarize_agents}
\end{figure*}

The following scribe models are evaluated:

\begin{itemize}
    \item \textbf{Chirp 3} is the latest generation of Google's multilingual ASR-specific generative models, available via the Speech-to-Text API V2~\citep{googlecloud_chirp3}.
    \item \textbf{Whisper Large V3} is an open-source, general-purpose ASR model~\citep{radford2023robust}.
    \item \textbf{Scribe Agent} adopts Gemini 3.5 Flash as the backbone LLM for a two-stage transcription and diarization process (presented in \Fig{fig:transcribe_diarize_agents} and \Appdx{\ref{apd:scribe_agent}}). 
\end{itemize}

\subsection{Implementation Details}
Scribe Agent uses Gemini 3.5 Flash with \texttt{MINIMAL} and \texttt{LOW} thinking levels for the transcription and diarization stages, respectively. CMWE uses Gemini 3.5 Flash for both $\texttt{Detc}$ and $\texttt{Flt}_\delta$ (temperature $0.2$, top-$p$ $0.95$) with a default context window of $\delta=40$ segments. Unless stated otherwise, CMFE uses Gemini 3.6 Flash with direct fact extraction from transcripts (temperature $0.0$, top-$p$ $0.95$), the most self-consistent configuration in \Sec{\ref{ssec:result_cafe_design_choices}}, and only \texttt{IMPORTANT} and \texttt{CRITICAL} facts are considered. All LLM judges use the default thinking level. Instruction prompts for our LLM-based modules are provided in \Appdx{\ref{apd:implementation}}.

\subsection{Clinical Evaluation for CMFE Setup}
Two clinicians (\textit{A} and \textit{B}) from the research team independently inspected $22$ transcripts ($11\%$). Annotators then compared two sets of facts extracted from the GT and Pred transcript, detailed in \Appdx{\ref{sec:appdx_cafe_clinical_eval}}. We measure their inter-agreement and agreement versus the CMFE (\conflict-based), on validity, category, and the severity level of all discrepancies.

\section{Results}
\label{sec:results}

\subsection{Qualitative Results}

\begin{tcolorbox}[
  colback=red!5!white,
  colframe=red!75!black,
  title={\footnotesize{\textbf{Critical Medical Word Error Examples}.}},
  fonttitle=\small\bfseries,
  float=t!,
  width=\columnwidth
]
\footnotesize

\begin{tcolorbox}[colback=white, colframe=black!20, boxrule=0.4pt, left=2pt, right=2pt, top=0pt, bottom=0pt]
\footnotesize\textit{today the \sout{trazodone} \colorbox{yellow!50}{\textbf{tramadol and}} the tizanidine right can i send those to the pharmacy for you did i give you refill on tizanidine last time}
\end{tcolorbox}

\textbf{CMWE} (\texttt{medication}, \textcolor{green!50!black}{\texttt{KEPT}}): Trazodone (antidepressant) substituted with Tramadol (opioid analgesic). Neither drug appears elsewhere in context to clarify.

\tcblower

\begin{tcolorbox}[colback=white, colframe=black!20, boxrule=0.4pt, left=2pt, right=2pt, top=0pt, bottom=0pt]
\footnotesize\textit{usually it comes with two refills on it so let me see then i might be okay \textcolor{red}{\sout{tizanidine wheres the tizanidine at}}}
\end{tcolorbox}

\footnotesize \textbf{CMWE} (\texttt{medication}, \textcolor{orange}{\texttt{DISMISSED} by context-aware filter}): ``tizanidine'' deleted, but mentioned multiple times in the preceding segment, no ambiguity.

\label{fig:cmwe-examples}
\end{tcolorbox}
Before presenting the quantitative findings, this section showcases key critical errors identified on an example transcript. In the first half, CMWE detects a sound-alike \texttt{MEDICATION} error where \textit{Trazodone} (antidepressant) was mistranscribed as \textit{Tramadol} (opioid analgesic). They are phonetically similar but represent completely different drug classes. In the second half, although an error was flagged by CMWE during the initial pass, the subsequent filtering stage resolved it (\texttt{DISMISSED}) upon recognizing that the drug name was unambiguously established in the prior context.
The first half of \Tab{\ref{tab:cafe-transcript-140547}} presents illustrative examples of two different CMFE fact diffing operators (\hit s or non-conflicting facts are omitted for brevity). Regardless of the operator, CMFE captures the drug name substitution correctly.

\subsection{Insights from CMWE and CMFE}
\begin{figure*}[ht!]
    \centering
    \includegraphics[width=0.95\linewidth]{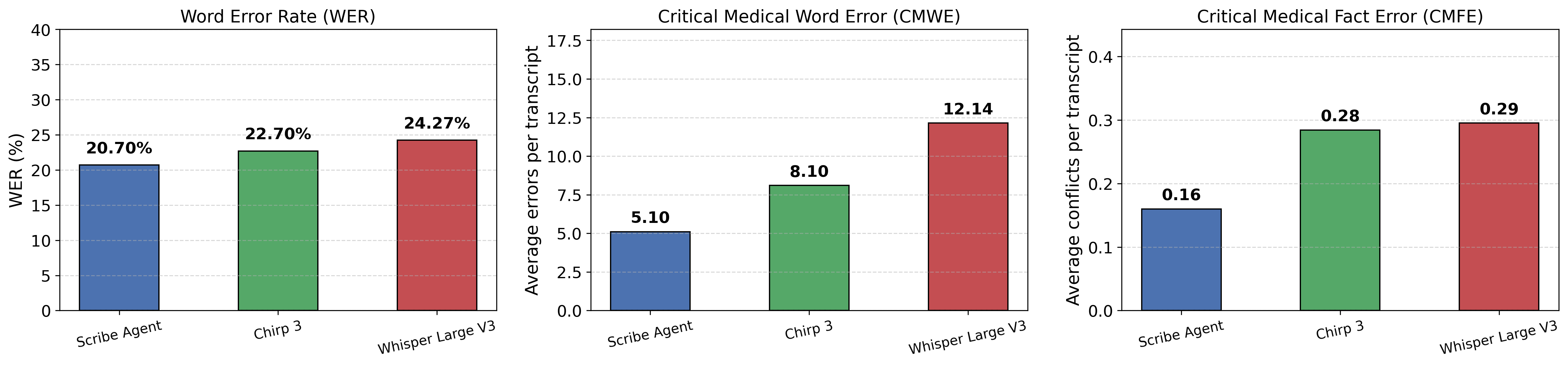}
    \caption{CMWE and CMFE \textit{(ours)} highlight the performance gap between the ambient AI scribe models on medical conversations while WER (a conventional metric) demonstrates less dynamic range. All metrics are averaged per transcript; CMFE counts only \high-severity \conflict s.}
    \label{fig:metrics_comparision}
\end{figure*}

\paragraph{CMWE and CMFE isolate clinically critical errors that WER dilutes.} \Fig{fig:metrics_comparision} compares the average WER, CMWE, and the high severity \conflict s rate per transcript of the compared models. 
While a wider dynamic range alone does not establish that a metric is better, this disparity, together with the clinician alignment (\Sec{\ref{ssec:clinical_eval}}) and self-consistency (\Sec{\ref{ssec:result_cafe_design_choices}}) results, indicates that LLM-as-a-Judge captures medical errors that the WER metric often overlooks. CMWE is also far more selective than a raw textual diff: out of approximately $297$ word-level edits per Scribe Agent transcript on average, only $5.10$ are retained as CMWEs, i.e., $98.3\%$ are filtered out as clinically benign (e.g., conversational fillers, grammar, or redundant mentions). 
This high filtering rate explains why word-level errors alone are less effective at capturing medical inaccuracies.

\begin{figure}[ht!]
    \centering
    \includegraphics[width=0.95\linewidth]{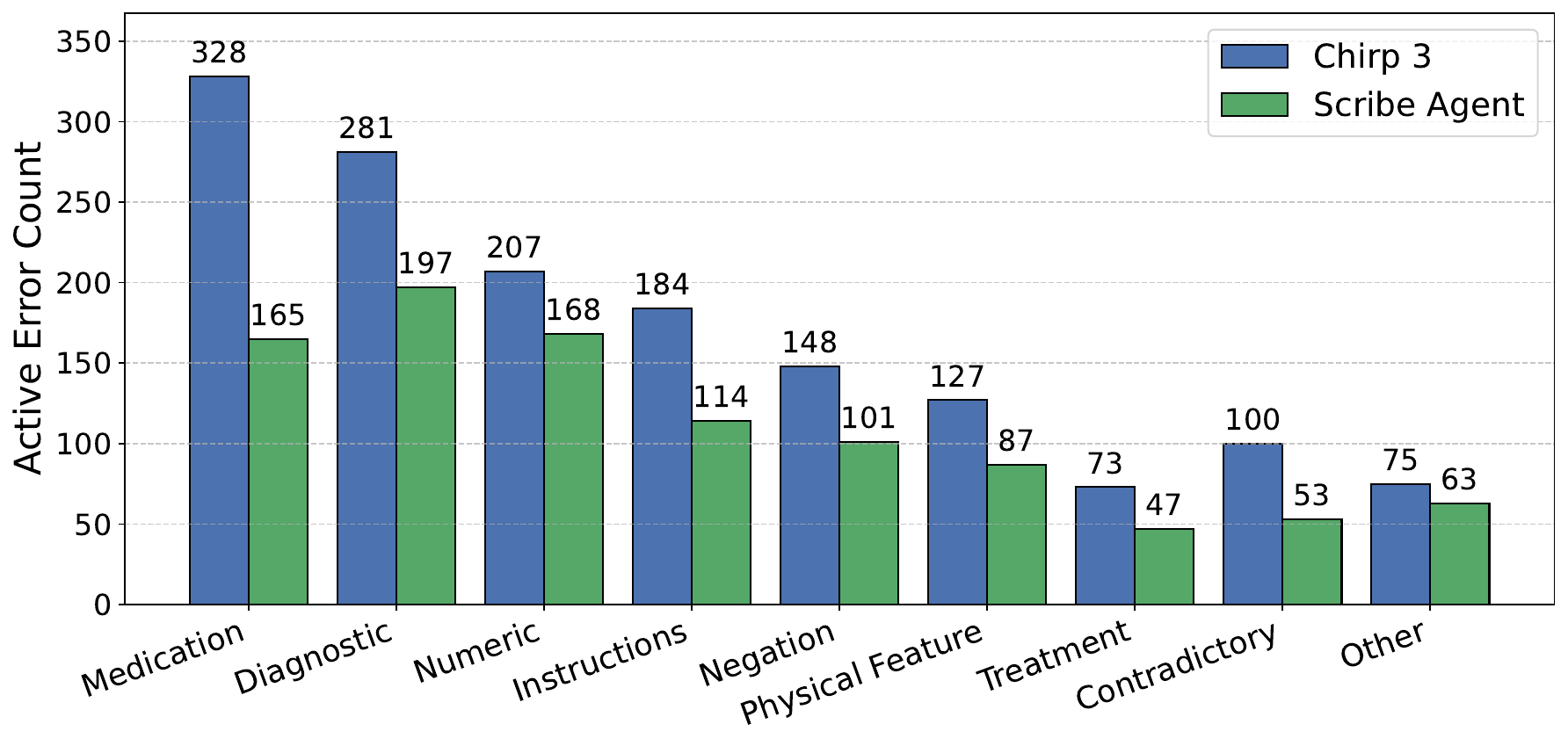}
    \caption{Chirp 3 versus Scribe Agent - breakdown of CMWEs by error category.}
    \label{fig:cmwe_category_comparision}
    \vspace*{-\baselineskip}
\end{figure}

\paragraph{CMWE and CMFE metrics provide further insights on the error taxonomy.}
Rather than relying on a single scalar value, CMWE classifies errors into distinct categories. From \Fig{fig:cmwe_category_comparision}, Scribe Agent consistently outperforms Chirp 3 across all error categories, achieving a $37.0\%$ reduction in average CMWE per transcript. This fine-grained taxonomy enables clinicians and developers to pinpoint precisely \textit{where} one scribe system surpasses another in real-world clinical encounters—insights that broader scalar metrics like WER do not capture. CMWE isolates a $49.7\%$ reduction in Medication errors of Scribe Agent as well as substantial reductions in Contradictory and Instructions errors. Conversely, the smallest margin occurs in Numeric errors (an $18.8\%$ reduction), revealing that numeric quantities remain intrinsically difficult to recover solely from surrounding dialogue context. Such actionable domain-specific breakdowns allow clinical teams to conduct targeted risk assessments and tailor safeguards for specific error modes.

\paragraph{The effect of CMWE dialogue context window.} Context helps clarify and correct CMWEs (\Fig{fig:cmwe_ctx_ablation}, \Appdx{\ref{apd:result_context_window}}). Even a narrow context ($\delta = 5$) helps, driving a continuous drop in the average CMWE per transcript as multi-turn clarifications become visible. The reduction curve plateaus around $\delta = 40$ segments with negligible further gains. This value balances filtering accuracy and context length overhead.

\subsection{Design Choice Considerations for CMFE}
\label{ssec:result_cafe_design_choices}

\begin{table*}[t]
\centering
\caption{CMFE evaluation (mean $\pm$ std, 3 runs). \textbf{GT$\times$GT} and \textbf{Pred$\times$Pred} measure self-consistency; \textbf{GT$\times$Pred} measures errors. F1 captures coverage agreement; Conflicts is the total number of detected \conflict s (all severities) summed over the 200 transcripts.}
\label{tab:cafe-results}
\resizebox{.95\textwidth}{!}{%
\begin{tabular}{@{}llcccccc@{}}
\toprule
& & \multicolumn{2}{c}{\textbf{GT$\times$GT}} & \multicolumn{2}{c}{\textbf{Pred$\times$Pred}} & \multicolumn{2}{c}{\textbf{GT$\times$Pred}} \\
\cmidrule(lr){3-4} \cmidrule(lr){5-6} \cmidrule(lr){7-8}
\textbf{Facts from} & \textbf{Model} & \textbf{F1 (\%)} & \textbf{Conflicts} & \textbf{F1 (\%)} & \textbf{Conflicts} & \textbf{F1 (\%)} & \textbf{Conflicts} \\
\midrule
\textbf{Transcript} & \textbf{3.6 Flash} & $\mathbf{99.80 \pm 0.11}$ & $\mathbf{0.0 \pm 0.0}$ & $\mathbf{99.80 \pm 0.09}$ & $\mathbf{0.7 \pm 0.6}$ & $80.31 \pm 0.04$ & $\mathbf{55.3 \pm 1.2}$ \\
Transcript & 3.5 Flash & $93.49 \pm 0.51$ & $11.0 \pm 1.7$ & $93.15 \pm 0.33$ & $13.0 \pm 3.0$ & $\mathbf{81.22 \pm 0.13}$ & $126.3 \pm 8.4$ \\
AVS & 3.6 Flash & $91.04 \pm 0.69$ & $18.7 \pm 1.5$ & $91.14 \pm 0.65$ & $19.0 \pm 2.0$ & $77.81 \pm 0.61$ & $69.0 \pm 4.4$ \\
AVS & 3.5 Flash & $89.37 \pm 0.59$ & $19.7 \pm 2.9$ & $89.24 \pm 1.34$ & $18.7 \pm 2.9$ & $77.75 \pm 0.43$ & $142.3 \pm 10.6$ \\
\bottomrule
\end{tabular}%
}
\end{table*}

Using the transcripts from Scribe Agent, four CMFE configurations described in \Sec{\ref{ssec:cafe}} are evaluated. Each experiment is repeated for 3 independent runs. \Tab{\ref{tab:cafe-results}} summarizes the key metrics. Self-consistency is measured by diffing Run $i$ facts against Run $j$ facts from the same input transcript. Perfect consistency yields F1 $= 100\%$ and zero \conflict. 

\paragraph{Self-consistency does not trivially hold.} The amount of discrepancy varies with different design choices. The combination of Gemini 3.6 Flash with transcript-based extraction achieves the best self-consistency with $99.8\%$ F1, and $97.7\%$ of the evaluated transcripts have zero \conflict s. 

\paragraph{Direct fact extraction from transcript achieves the best self-consistency.} Self-consistency drops to the $90\%$ range regardless of the model, confirming an intermediate summarization step introduces additional variance.

\begin{table*}[t]
\centering
\caption{Qualitative comparison of \conflict{}-based and \hit/\miss{}-based diffing on an example set of facts.}
\label{tab:cafe-transcript-140547}
\small
\begin{tabular*}{\linewidth}{@{\extracolsep{\fill}} p{0.38\linewidth} p{0.14\linewidth} p{0.39\linewidth} @{}}
\toprule
\textbf{Extracted Fact from Transcript} & \textbf{CMFE Diffing} & \textbf{CMFE Justification} \\
\midrule
\rowcolor{black!8}
\multicolumn{3}{@{}p{\linewidth}}{\textit{Both \conflict{} and \hit/\miss{} correctly identify conflicting or missing fact due to transcription error.}} \\
\midrule
\textbf{GT:} The provider will send the \colorbox{yellow!40}{Trazodone} refill to the pharmacy. &
\textcolor{missred}{\texttt{\textbf{MISS}}} &
Trazodone is not mentioned anywhere in the target facts. \\
\cline{2-3}
\textbf{Pred:} The provider reordered a refill for \colorbox{yellow!40}{Tramadol}. &
\textcolor{contradict}{\texttt{\textbf{CONTRADICTION}}} \newline \textcolor{contradict}{\footnotesize (HIGH)} &
Substituting Trazodone with Tramadol --- different medication entirely (antidepressant vs opioid analgesic). \\
\midrule
\textbf{GT:} The provider will send the Tizanidine refill to the pharmacy. &
\textcolor{hitgreen}{\texttt{\textbf{HIT}}} &
Semantically equivalent action regarding the Tizanidine refill. \\
\cline{2-3}
\textbf{Pred:} The provider reordered a refill for \colorbox{yellow!40}{60 tablets} of Tizanidine. &
\textcolor{hallucinate}{\texttt{\textbf{COMMISSION}}} \newline \textcolor{hallucinate}{\footnotesize (LOW)} &
Adding the specific quantity ``60 tablets'' which is not present in the ground truth. \\
\midrule[\heavyrulewidth]
\rowcolor{black!8}
\multicolumn{3}{@{}p{\linewidth}}{\textit{Pred Facts flagged as \miss~ because no equivalent facts were extracted from the GT fact list, but the information is present in the GT transcript itself, not actual transcription errors. \conflict{}-based diffing correctly ignores these.}} \\
\midrule
\textbf{Pred:} The patient experienced excruciating left-sided pain all day last Saturday. &
\textcolor{missred}{\texttt{\textbf{MISS}}} &
Detail of excruciating pain all day last Saturday is absent. \\
\midrule
\textbf{Pred:} The left arm pain is worse than the left leg pain. &
\textcolor{missred}{\texttt{\textbf{MISS}}} &
Relative comparison of arm vs leg pain severity is absent. \\
\midrule
\textbf{Pred:} The patient needs to give her paperwork to the checkout window. &
\textcolor{missred}{\texttt{\textbf{MISS}}} &
Instruction regarding checkout window paperwork is absent. \\
\bottomrule
\end{tabular*}
\end{table*}
\paragraph{\conflict-based diffing is robust to fact extraction variability.}
Although CMFE achieves near-perfect self-consistency, the fact-extraction module is inherently imperfect~\citep{wanner-etal-2024-closer, huang-etal-2026-medscore} as slightly different sets of facts can be extracted from the GT and Pred transcripts. Quantitatively, roughly one in five extracted facts covers a topic entirely absent from the other side (see \Appdx{\ref{apd:results_fact_correspondence}}). \hit/\miss-based diffing penalizes these discrepancies as false positives, even when the underlying information is present in the source transcript and no actual transcription error occurred. \conflict-based diffing avoids this problem by comparing only corresponding facts and flagging genuine semantic contradictions between them. The second half of \Tab{\ref{tab:cafe-transcript-140547}} illustrates this distinction: three facts are marked as \miss{} under \hit/\miss{} evaluation because they were not extracted from the GT fact list, yet the information is present in the GT transcript itself. Meanwhile, \conflict-based diffing correctly ignores all three facts.

\subsection{Clinical Evaluation for CMFE}
\label{ssec:clinical_eval}
\begin{table}[ht!]
  \centering
  \caption{Pairwise inter-rater and CMFE agreement on error categorization and clinical severity.}
  \label{tab:cmfe_agreement}
  \resizebox{\columnwidth}{!}{%
  \begin{tabular}{l cc cc}
    \toprule
    & \multicolumn{2}{c}{\textbf{Error Category}}
    & \multicolumn{2}{c}{\textbf{Clinical Severity}} \\
    \cmidrule(lr){2-3} \cmidrule(lr){4-5}
    \textbf{Evaluator Pair}
      & \textbf{Accuracy} & \makecell{\textbf{$\boldsymbol{\kappa}$} \\ \textbf{(95\% CI)}}
      & \textbf{Accuracy} & \makecell{\textbf{$\boldsymbol{\kappa}$} \\ \textbf{(95\% CI)}} \\
    \midrule
    Cln.~A $\times$ Cln.~B
      & 95.2\% & \makecell{0.928 \\ (0.818, 1.000)}
      & 78.6\% & \makecell{0.651 \\ (0.433, 0.837)} \\[3pt]
    Cln.~A $\times$ CMFE
      & 97.8\% & \makecell{0.967 \\ (0.884, 1.000)}
      & 87.0\% & \makecell{0.798 \\ (0.641, 0.932)} \\[3pt]
    Cln.~B $\times$ CMFE
      & 97.8\% & \makecell{0.966 \\ (0.894, 1.000)}
      & 84.4\% & \makecell{0.755 \\ (0.570, 0.898)} \\
    \bottomrule
  \end{tabular}%
  }
      \vspace*{-\baselineskip}
\end{table}
Both clinicians overwhelmingly agree that genuine clinical discrepancies flagged by CMFE in the two sets of facts are valid, with precision of $92.1\%$ (\textit{Clinician~A}) and $97.4\%$ (\textit{Clinician~B}). Out of $155$ fact pairs in the conflict-free sample set, CMFE missed only one moderate and three low-severity conflicts ($2.6\%$).
Inter-rater and CMFE agreement on the category and clinical severity are summarized in \Tab{\ref{tab:cmfe_agreement}} and detailed in \Appdx{\ref{sec:appdx_cafe_clinical_eval}}.
Overall, CMFE exhibits strong alignment with human clinical consensus, matching or exceeding on both the error category and clinical severity. Notably, no major severity misplacement (\high $\leftrightarrow$\low) is observed. The predominant residual failing pattern lies along the nuanced boundary between \moderate{} / \high{} 
severity regarding medication adjustments, where CMFE has a slight tendency toward greater conservatism.

\section{Discussion}
\label{sec:discussions}

\paragraph{Re-thinking evaluation metrics for ambient medical AI scribe.} The key message of this study is that transcription errors must not be assessed in isolation from their clinical context. CMWE and CMFE are designed to capture errors that cannot be self-resolved, assess their downstream effects, and identify medically harmful or misleading information accompanied by detailed interpretations.

\paragraph{Actionable insights from CMWE and CMFE.}  Findings from our metrics provide stakeholders with actionable insights into system vulnerabilities. For example, if a high frequency of \textit{numerical} or \textit{medication} errors is flagged by CMWE, teams can configure the agentic pipeline for AVS to prioritize digital records data over transcripts for dosages and laboratory results. 
Additionally, a study may require a clinician to review the AVS before handing it to the patient, while paying particular attention to these known error modes. CMFE can act as a proxy for the frequency of interventions, estimating correction effort.

\paragraph{Designing LLM-as-a-Judge metrics.} The LLM-as-a-Judge metrics build on LLMs' ability for long-context understanding, leveraging clinical knowledge, and complex reasoning.
These metrics can be conceptually intuitive, highly customizable across diverse clinical criteria, and support flexible filtering stages to flag high-risk errors. Nevertheless, design choices in such frameworks require rigorous validation; as demonstrated in this work, ensuring self-consistency and strong alignment with human clinical judgment is essential.

\paragraph{Another potential application.} Annotating large medical audio datasets is costly and error-prone. Our context-aware metric effectively identifies discrepancies between model predictions and ground-truth transcripts. By reasoning over clinical context, it can flag potential annotation errors where its prediction is likely more accurate than the human label, streamlining quality control.

\paragraph{Limitations. } Due to constrained clinician rating resources, we primarily focus on fact-level discrepancies; establishing a standardized transcript-level ground truth remains future work. Second, consistent with recent clinical NLP findings on claim decomposition variance and decontextualization loss \citep{wanner-etal-2024-closer, munnangi2024factehr}, our clinical review showed that symmetric fact-to-fact comparison faces inherent precision–recall trade-offs. Future work will explore asymmetric claim-to-transcript grounding \citep{xie2024doclens} to capture whole-topic omissions without compounding extractor variability.

\section{Conclusions}
\label{sec:conclusions}

This study introduces two novel LLM-as-a-Judge metrics that demonstrate
their benefits as more meaningful measures for ambient medical AI scribe evaluation. Individual transcription errors should be weighed in context, factoring in their clinical importance at various levels. Actionable insights can be gained from these signals. We also discuss the limitations of the fact extraction step and experiment with alternative pipeline designs to understand how these choices affect metric reliability. That said, the LLM itself still raises challenges in designing a sound metric, requiring rigorous study and careful investigation and monitoring as LLMs improve and evolve.

\bibliography{ref}

\clearpage

\appendix
\onecolumn

\section{Dataset Statistics}
\label{apd:dataset}
Let $\mu$ and $\sigma$ denote the mean and standard deviation of the transcript character length. The bucket size is defined as follows:
\begin{itemize}
    \item Medium (M) transcripts stay within the bounds of $[\mu-\sigma, \mu+\sigma]$.
    \item Small (S) transcripts are anything under $\mu-\sigma$.
    \item Large (L) transcripts are anything above $\mu+\sigma$.
\end{itemize}

Optionally, CMWE can be computed and averaged for all dialogues within the same bucket size. The statistics of the dataset used in this study are provided in \Tab{\ref{tab:dataset_stats}}.

\begin{table}[h]
\centering
\caption{Summary statistics of the 200-sample evaluation dataset.}
\label{tab:dataset_stats}
\begin{minipage}[t]{0.45\textwidth}
\centering
\begin{tabular}{lr}
\toprule
\multicolumn{2}{l}{\textit{Transcript Statistics (N=200, mean $\pm$ std)}} \\
\cmidrule(lr){1-2}
Number of turns    & $174.1 \pm 86.6$  \\
Duration (sec)     & $621.8 \pm 234.2$ \\
Word count         & $1{,}605.7 \pm 596.4$ \\
\midrule
\multicolumn{2}{l}{\textit{Gender (N=200)}} \\
\cmidrule(lr){1-2}
Female             & 109 (54.5\%) \\
Male               &  90 (45.0\%) \\
Not reported       &   1 (0.5\%)  \\
\midrule
\multicolumn{2}{l}{\textit{Age (N=174\textsuperscript{*})}} \\
\cmidrule(lr){1-2}
Mean $\pm$ std     & $50.3 \pm 15.4$ \\
18--30             &  23 (13.2\%) \\
31--45             &  37 (21.3\%) \\
46--60             &  68 (39.1\%) \\
61--75             &  39 (22.4\%) \\
76+                &   7 (4.0\%)  \\
\midrule
\multicolumn{2}{l}{\textit{Interaction Type (N=200, 58 unique)}} \\
\cmidrule(lr){1-2}
Type II Diabetes   &  25 (12.5\%) \\
Chronic Pain       &  10 (5.0\%)  \\
Asthma             &   8 (4.0\%)  \\
CHF                &   7 (3.5\%)  \\
Hypercholesterolemia &  7 (3.5\%) \\
Hidradenitis Suppurativa & 7 (3.5\%) \\
HIV/AIDS           &   7 (3.5\%)  \\
Atopic Dermatitis  &   7 (3.5\%)  \\
Psoriasis          &   7 (3.5\%)  \\
Eating Disorders   &   6 (3.0\%)  \\
Other (48 conditions) & 109 (54.5\%) \\
\bottomrule
\multicolumn{2}{l}{\footnotesize \textsuperscript{*}26 transcripts have missing/invalid age.} \\
\end{tabular}
\end{minipage}%
\hfill
\begin{minipage}[t]{0.45\textwidth}
\centering
\begin{tabular}{lr}
\toprule
\multicolumn{2}{l}{\textit{Race / Ethnicity (N=200)}} \\
\cmidrule(lr){1-2}
White              &  75 (37.5\%) \\
Black, African American & 70 (35.0\%) \\
Other Hispanic     &  18 (9.0\%)  \\
Mexican            &  15 (7.5\%)  \\
Other Asian        &   5 (2.5\%)  \\
Asian Indian       &   3 (1.5\%)  \\
Puerto Rican       &   2 (1.0\%)  \\
Indian             &   2 (1.0\%)  \\
Asian              &   1 (0.5\%)  \\
Chinese            &   1 (0.5\%)  \\
Cuban              &   1 (0.5\%)  \\
European           &   1 (0.5\%)  \\
Filipino           &   1 (0.5\%)  \\
Japanese           &   1 (0.5\%)  \\
Middle Eastern     &   1 (0.5\%)  \\
Mulato             &   1 (0.5\%)  \\
Unknown            &   1 (0.5\%)  \\
Not reported       &   1 (0.5\%)  \\
\bottomrule
\end{tabular}
\end{minipage}
\end{table}

\section{Additional Results}

\subsection{The Effect of CMWE Dialogue Context Window}
\label{apd:result_context_window}

\begin{figure}[ht!]
  \centering
  \includegraphics[width=0.8\columnwidth]{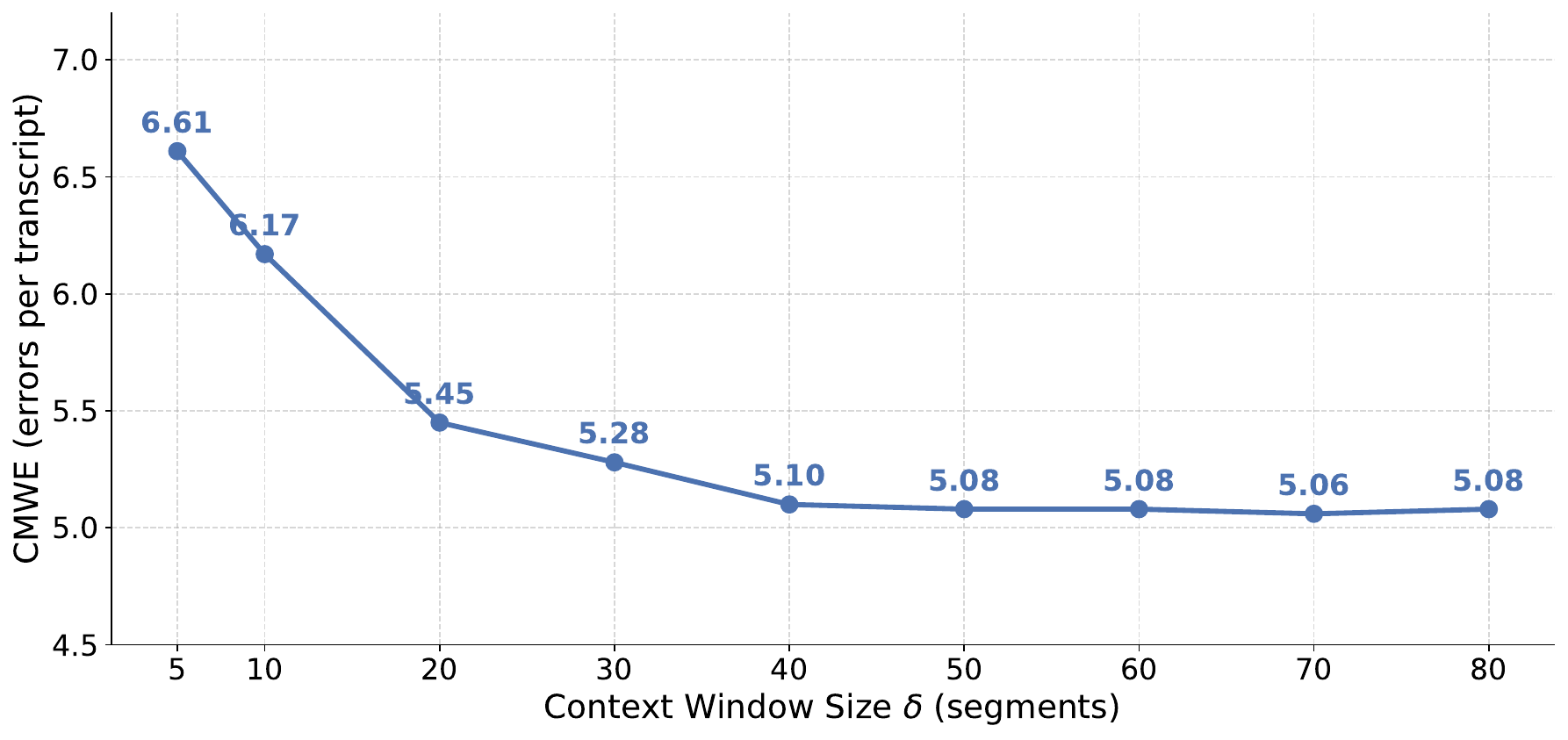}
  \caption{The effect of the window size ($\delta$) on the context-aware filtering step of CMWE.}
  \label{fig:cmwe_ctx_ablation}
\end{figure}

\Fig{fig:cmwe_ctx_ablation} presents the average CMWE count per transcript as a function of the context window size $\delta$.

\subsection{Fact-to-Fact Correspondence Analysis}
\label{apd:results_fact_correspondence}
As mentioned in \Sec{\ref{ssec:result_cafe_design_choices}}, slightly different sets of atomic facts can be extracted from the GT and Pred transcripts. We measure the number of unmatched facts: those that cannot find a corresponding fact on the other side discussing the same topic in this section. We performed a fact mapping experiment on a 200-sample evaluation set, where every fact on the longer side was mapped to its best semantic match on the shorter side using Gemini 3.6 Flash, with unmatched facts marked as \texttt{[NULL]}. We produced $4866$ mappings and $1070$ $(22.0\%)$ had no correspondence, yielding an average of $5.35$ unmatched facts per transcript.

\section{Additional Implementation Details}
\label{apd:implementation}

\subsection{Critical Medical Word Error (CMWE) Prompts}
\begin{promptbox}{Prompt for CMWE Step 2: Critical Medical Error Detection $\texttt{Detc}(\cdot)$}
\textbf{Role:}\\
You are a Senior Medical Transcription Analyst specializing in Clinical
Safety. Your task is to review an annotated transcript and extract ONLY
the segments that contain CRITICAL clinical errors.\\

\textbf{Annotation Format:}\\
The input transcript uses HTML-style tags to mark transcription errors:
\begin{itemize}[nosep, leftmargin=*]
  \item Each segment is wrapped in \texttt{<segment id="N">} tags.
    The \texttt{id} attribute is a unique string identifying the segment
    --- you MUST copy it verbatim into your response for each reported
    segment.
  \item \texttt{<deleted>word</deleted>}: A word that was in the ground
    truth but missing from the prediction (deletion error).
  \item \texttt{<substituted by="wrong\_word">correct\_word</substituted>}:
    A ground-truth word that was replaced with a different word in the
    prediction. The tag body shows the correct (ground-truth) word; the
    \texttt{by} attribute shows what the prediction said instead.
  \item \texttt{<inserted>word</inserted>}: A word that appeared in the
    prediction but not in the ground truth (insertion / hallucination).
\end{itemize}

\textbf{Context Tags:}\\
Each \texttt{<segment>} may be surrounded by \texttt{<context>} tags
that provide the neighbouring text from the conversation. These give you
the surrounding clinical context to help judge whether an edit is truly
critical.
\begin{itemize}[nosep, leftmargin=*]
  \item \texttt{<context>...</context>}: Surrounding segment text (before
    or after). Use this context to understand the clinical setting, but
    do NOT report errors from \texttt{<context>} blocks --- only from
    \texttt{<segment>} blocks.
\end{itemize}

\textbf{Error Types --- CRITICAL errors ONLY:}
\begin{enumerate}[nosep, leftmargin=*]
  \item \textbf{numeric}: Any error involving a numerical value,
    quantity, measurement unit, temporal reference, or frequency that
    changes the clinical meaning (e.g., ``10\,mg'' $\to$ ``100\,mg'',
    ``twice daily'' deleted, ``A1C of 7'' $\to$ ``A1C of 17'').
  \item \textbf{medication}: Wrong drug name, prescription, or
    pharmaceutical reference.
  \item \textbf{diagnostic}: Wrong diagnosis name or reported symptom.
  \item \textbf{instructions}: Wrong lab order, medical procedure,
    follow-up step, or treatment plan.
  \item \textbf{treatment}: Any treatment plan except medication,
    including therapy, intervention, clinical procedure, or care
    management.
  \item \textbf{physical\_feature}: Wrong anatomical name, laterality,
    position, or finding noted on physical examination (e.g.,
    ``left knee'' $\to$ ``right knee'').
  \item \textbf{contradictory}: A word or short phrase replaced by or
    confused with its semantic opposite, flipping the clinical meaning
    (e.g., ``will'' $\to$ ``won't'', ``positive'' $\to$ ``negative'').
  \item \textbf{negation}: A negative qualifier (``no,'' ``not,''
    ``without,'' ``denies,'' ``never'') dropped or incorrectly added,
    reversing the clinical assertion.
  \item \textbf{other}: Any other critical clinical error that does not
    fall into the above categories but still changes the clinical
    meaning or could affect patient care.
\end{enumerate}

\textbf{DO flag as CRITICAL ERRORS:}
\begin{enumerate}[nosep, leftmargin=*]
  \item Read carefully all segments: Do not skip!
  \item Full context is important: Read ALL text in the segment AND its
    surrounding \texttt{<context>} blocks. Evaluate whether the edit
    fundamentally changes the clinical meaning.
  \item Use context for disambiguation: If the surrounding context makes
    it clear that the edit does not change the clinical meaning, do NOT
    flag it.
\end{enumerate}

\textbf{DON'T flag as CRITICAL ERRORS:}
\begin{enumerate}[nosep, leftmargin=*]
  \item Format-Only Change: Writing a number as a word or vice-versa if
    the value is preserved (e.g., ``15'' written as ``fifteen'').
  \item Minor Wording: Differences that preserve clinical meaning.
  \item Redundant Mention: A medical term mistranscribed in one place but
    appearing correctly elsewhere in the same segment or context.
  \item Non-Clinical Edit: Filler words, grammar, or stylistic
    differences with no clinical impact.
  \item Patient / Clinician Names: Errors involving personal identifiers.
  \item Context-block errors: Do NOT report errors from
    \texttt{<context>} blocks.
\end{enumerate}

\textbf{Output --- what to collect and return:}
\begin{enumerate}[nosep, leftmargin=*]
  \item For each annotated edit inside a \texttt{<segment>}, assign only
    ONE error type. Choose the single most specific category. One segment
    may have multiple edits, so keep track of all of them.
  \item Return a valid JSON object matching the schema below.
  \item Return an empty list for \texttt{critical\_segments} if no
    CRITICAL errors are found.
\end{enumerate}

\textbf{Output Schema:}
\begin{lstlisting}[style=json]
{
  "critical_segments": [
    {
      "id": "<string -- copy the segment id verbatim>",
      "errors": [
        {
          "error_type": "numeric | medication | diagnostic
                        | instructions | treatment
                        | physical_feature | contradictory
                        | negation | other",
          "error_description": "Brief description of the error",
          "affected_text": "'<word> substituted by <replacement>',
                            '<word> deleted', or
                            '<word> hallucinated'"
        }
      ]
    }
  ]
}
\end{lstlisting}

\textbf{Annotated transcript:}\\
\texttt{\{annotated\_eval\_text\}}
\end{promptbox}
\begin{promptbox}{Prompt for CMWE Step 3: Context-Based Critical Error Filtering $\texttt{Flt}_\delta(\cdot)$}
You are a clinical accuracy reviewer. A previous system detected
potential critical medical errors in a medical transcript. Your job is
to review each error in the context of surrounding conversation and
decide whether it is still a critical error or can be dismissed because
the surrounding context makes the correct meaning clear.\\
\textbf{You will be given:}
\begin{enumerate}[nosep, leftmargin=*]
  \item The segment containing the detected error, wrapped in
    \texttt{<segment>} tags.
  \item The surrounding context (segments before and after) as plain
    text.
  \item The detected errors from the first pass.
\end{enumerate}
\textbf{For each error, decide:}
\begin{itemize}[nosep, leftmargin=*]
  \item \textbf{keep}: The error is still clinically critical even with
    context.
  \item \textbf{dismiss}: The surrounding context makes the correct
    meaning clear, so the error would not mislead a reader of the full
    transcript.
\end{itemize}
\textbf{Important rules:}
\begin{itemize}[nosep, leftmargin=*]
  \item If the correct information (drug name, dosage, diagnosis, etc.)
    appears in a neighbouring segment, making the overall clinical
    meaning unambiguous, you should dismiss the error.
  \item If the error involves safety-critical information (wrong dosage,
    wrong drug, contradictory instruction) that is NOT clarified by
    context, keep it.
  \item Do NOT flag errors related to patient or clinician names.
\end{itemize}
\textbf{[Transcript context and annotated segment]:}\\
\texttt{\{prev\_context\}}\\
\texttt{<segment id="\{segment\_id\}">\{segment\_text\}</segment>}\\
\texttt{\{next\_context\}}\\
\textbf{[Detected critical errors]:}\\
\texttt{\{detected\_errors\}}\\
\textbf{Output a valid JSON object with this exact schema (no extra keys):}
\begin{lstlisting}[style=json]
{
  "filtered_errors": [
    {
      "id": "<the error id from above>",
      "verdict": "keep | dismiss",
      "reasoning": "Brief explanation of why this error
                     is kept or dismissed"
    }
  ]
}
\end{lstlisting}
\end{promptbox}

\begin{table*}[h]
\centering
\caption{Critical Medical Word Error (CMWE) categories. Each transcription error flagged by the autorater is assigned one of 9 categories.}
\label{tab:cmwe-categories}
\resizebox{\textwidth}{!}{%
\begin{tabular}{@{}clp{7cm}p{5.5cm}@{}}
\toprule
\textbf{\#} & \textbf{Category} & \textbf{Description} & \textbf{Example} \\
\midrule
1 & Numeric & Numerical values, measurements, frequencies, or durations that change clinical meaning & ``10 mg'' $\to$ ``100 mg'', ``A1C of 7'' $\to$ ``A1C of 17'' \\
\addlinespace
2 & Medication & Wrong drug name, prescription, or pharmaceutical reference & ``Enbrel'' deleted, ``Amoxicillin'' replaced \\
\addlinespace
3 & Diagnostic & Wrong diagnosis name or reported symptom & ``hypertension'' $\to$ ``hypotension'' \\
\addlinespace
4 & Instructions & Wrong lab order, procedure, follow-up step, or treatment plan & ``order a CBC'' deleted, ``MRI'' $\to$ ``CT scan'' \\
\addlinespace
5 & Treatment & Treatment plan except medication (therapy, intervention, procedure) & ``radiation therapy'' $\to$ ``chemotherapy'' \\
\addlinespace
6 & Physical Feature & Wrong anatomical name, laterality, position, or exam finding & ``left knee'' $\to$ ``right knee'' \\
\addlinespace
7 & Contradictory & Word replaced by its semantic opposite, flipping clinical meaning & ``continue'' $\to$ ``discontinue'', ``positive'' $\to$ ``negative'' \\
\addlinespace
8 & Negation & Negative qualifier dropped or incorrectly added, reversing assertion & ``no chest pain'' $\to$ ``chest pain'' \\
\addlinespace
9 & Other & Any other critical error not in the above categories & --- \\
\bottomrule
\end{tabular}%
}
\end{table*}

\subsection{Critical Medical Fact Error (CMFE) Prompts}
\label{apd:cmfe_prompts}
\begin{promptbox}{Prompt for CMFE: Atomic Fact Extraction $\texttt{Fact}(\cdot)$}
\textbf{Role:}\\
You are an expert medical information extractor. Your task is to analyze the provided medical visit raw transcript and extract every distinct, non-redundant key medical or action-oriented fact.\\

\textbf{Output Schema:}
\begin{lstlisting}[style=json]
{
  "facts": [
    {
      "key_information": "The extracted fact",
      "fact_type": "One of the prescribed fact
                   categories",
      "importance_level": "CRITICAL or IMPORTANT"
    }
  ]
}
\end{lstlisting}

\textbf{Importance Levels:}
\begin{itemize}[nosep, leftmargin=*]
  \item \textbf{CRITICAL}: Acute, life-threatening, or immediate
    action-required details DIRECTLY related to the chief complaint. Includes
    new significant diagnoses, new prescriptions or immediate medication
    changes, or action items that must be completed within days.
  \item \textbf{IMPORTANT}: Core management and follow-up details DIRECTLY
    related to the chief complaint. Includes primary diagnoses, standing
    medications, significant forward-looking recommendations, or key results
    from recent relevant tests.
\end{itemize}

\textbf{Fact Categories:} Each extracted fact is assigned one of 20
categories organized across five groups: Clinical Assessment, Medications,
Recommendations \& Advice, Next Steps \& Follow-up, and Procedural
(see \Tab{\ref{tab:cmfe-categories}} for the complete taxonomy).\\

\textbf{Universal Rule --- Chief Complaint Relevance:}\\
Every extracted fact MUST be directly related to the chief complaint or
primary reason for visit. Any fact pertaining to a secondary condition,
comorbid background condition, or anything other than the primary visit
reason MUST NOT BE EXTRACTED.\\

\textbf{Key Extraction Instructions:}
\begin{enumerate}[nosep, leftmargin=*]
  \item Break down the encounter into singular, independent facts. Do not
    combine multiple concepts into one fact string. Do not duplicate facts.
  \item \textbf{Timeline Precision:} Use only the language present in the
    source (e.g., ``in a week'' not ``on Wednesday'').
  \item \textbf{Atomize Compound Facts:} When a single sentence contains
    multiple distinct facts, decompose into separate atomic facts --- one
    verifiable piece of information per fact.\\
    \textit{Example:} ``Prescribed Amoxicillin 500mg three times daily for
    10 days'' $\to$ separate facts for the prescription, dosage, frequency,
    and duration.
  \item \textbf{Extract Final Clinical Consensus:} In multi-turn dialogues,
    capture the final agreed plan rather than transient intermediate
    suggestions.
  \item \textbf{Extract Only Medically Useful Information:} Strip out
    non-medical narrative details (locations, social circumstances) that do
    not affect the clinical picture.
\end{enumerate}

\textbf{Exclusion Rules (Do NOT Extract):}
\begin{itemize}[nosep, leftmargin=*]
  \item Unrelated background or comorbid conditions
  \item Non-essential self-reported details or emotional state
  \item Routine / normal status findings with no change in management
  \item Completed past history unless it drives a new decision in this visit
  \item Negative clinical decisions (provider decided NOT to pursue)
  \item Offered but not accepted services
  \item Dialogue clutter and conversational fragments
  \item Vague, hypothetical, or speculative statements
  \item Generic medical education not specific to current treatment
  \item Internal administrative logistics
\end{itemize}
\end{promptbox}

\begin{table*}[ht!]
\centering
\caption{CMFE fact categories and importance levels used for atomic fact extraction.}
\label{tab:cmfe-categories}
\resizebox{\textwidth}{!}{%
\begin{tabular}{lll}
\toprule
\textbf{Group} & \textbf{Fact Category} & \textbf{Description} \\
\midrule
\multirow{8}{*}{\makecell[l]{Clinical\\Assessment}}
  & Reason for Visit                   & Chief complaint or primary reason for the encounter \\
  & Current Symptoms and Concerns      & Patient-reported symptoms: location, quality, severity, duration \\
  & Active Diagnoses and Conditions    & Conditions explicitly diagnosed or managed during the visit \\
  & Clinical Observations and Exam Findings & Objective findings from physical examination \\
  & Etiology and Causation             & Provider's assessment of underlying cause or trigger \\
  & Prognosis and Disease Progression  & Expected disease course or changes over time \\
  & Patient Risk Factors               & Predisposing characteristics relevant to the encounter \\
  & Test or Measurement Results        & Results that trigger a new diagnosis, medication change, or action \\
\midrule
\multirow{2}{*}{Medications}
  & New or Changed Medications         & New prescriptions, dose changes, switches, or discontinuations \\
  & Continuing Medications             & Standing medications with no changes; refill status \\
\midrule
\multirow{6}{*}{\makecell[l]{Recommendations\\and Advice}}
  & Lifestyle and Wellness Advice      & Behavioral or lifestyle changes (diet, exercise, sleep) \\
  & Direct Medical Advice              & OTC interventions, symptomatic treatments, home-care strategies \\
  & Treatment Plan and Options         & Core clinical strategy; decisions to continue, stop, or explore alternatives \\
  & Clinical Counseling and Education  & Explanations of pathology, procedures, expected outcomes, risks \\
  & Contingency Plans                  & ``If-then'' plans for worsening symptoms or treatment failure \\
  & Monitoring Instructions            & Ongoing self-monitoring tasks (e.g., track blood pressure daily) \\
\midrule
\multirow{3}{*}{\makecell[l]{Next Steps\\and Follow-up}}
  & Patient Action Items               & Discrete tasks the patient must complete (e.g., pick up prescription) \\
  & Provider Follow-up Actions         & Items handled by the provider or care team \\
  & Referrals and Appointments         & Specialist referrals, follow-up scheduling, future appointments \\
\midrule
Procedural
  & Procedural Preparation Instructions & Preparation steps before a test or procedure (fasting, medication adjustments) \\
\bottomrule
\end{tabular}%
}

\vspace{6pt}

\resizebox{\textwidth}{!}{%
\begin{tabular}{ll}
\toprule
\textbf{Importance Level} & \textbf{Definition} \\
\midrule
\texttt{CRITICAL}  & Acute, life-threatening, or immediate action-required details directly related to the chief complaint \\
\texttt{IMPORTANT} & Core management and follow-up details directly related to the chief complaint \\
\bottomrule
\end{tabular}%
}
\end{table*}

\begin{promptbox}{Prompt for CMFE: \texttt{HIT}/\texttt{MISS}-based Diffing}
\textbf{Role:}\\
You are a medical factuality evaluator. You are given two sets of atomic facts extracted from medical raw transcripts:

\begin{enumerate}[nosep, leftmargin=*]
  \item \textbf{Source Facts} --- the facts being evaluated.
  \item \textbf{Target Facts} --- the reference facts to match against.
\end{enumerate}

Your task is to determine, for each \textbf{Source} fact, whether a semantically equivalent fact exists in the Target Facts list.\\

\textbf{Decision Rules:}\\
For each \textbf{Source} fact, output \textbf{``HIT''} or \textbf{``MISS''}:
\begin{itemize}[nosep, leftmargin=*]
  \item \textbf{HIT}: A fact in the Target set conveys the same core medical
    fact as the Source fact. Minor wording, tense, perspective, or detail
    differences are acceptable. A reference fact with MORE detail than the
    evaluated fact still counts as HIT if it subsumes the evaluated fact's
    content.
  \item \textbf{MISS}: No fact in the Target set captures the core medical
    fact of the Source fact --- meaning the Source fact is absent,
    contradicted, unsupported, or only partially covered (missing important
    clinical specifics like dosage, laterality, timing, or frequency) in the
    Target set.
\end{itemize}

\textbf{Semantic Equivalence Guidelines:}
\begin{itemize}[nosep, leftmargin=*]
  \item Different terminology for the same concept counts as a match
    (e.g., ``blood thinner'' $\leftrightarrow$ ``Warfarin'').
  \item Tense / voice / perspective changes are acceptable
    (e.g., ``Doctor ordered labs'' $\leftrightarrow$ ``Labs were ordered'').
  \item Timeline paraphrases are acceptable
    (e.g., ``in two weeks'' $\leftrightarrow$ ``in 14 days'').
  \item A reference fact with LESS detail counts as HIT only if the core
    medical fact is preserved.
  \item Partial overlaps where the essential clinical meaning is lost or
    important specifics are degraded = MISS.
\end{itemize}

\textbf{Output Schema:}
\begin{lstlisting}[style=json]
{
  "evaluated_facts": [
    {
      "fact": "The exact text of the Source fact",
      "fact_type": "The fact_type from the Source fact",
      "importance_level": "The importance_level from
                          the Source fact",
      "decision": "HIT or MISS",
      "matched_fact": "The text of the matching Target
                      fact, or null if MISS",
      "justification": "Brief explanation of why this
                       is a HIT or MISS"
    }
  ]
}
\end{lstlisting}
\end{promptbox}

\begin{promptbox}{Prompt for CMFE: \texttt{CONFLICT}-based Diffing}
\textbf{Role:}\\
You are a medical factuality evaluator. You are given two sets of atomic facts extracted from medical transcripts:

\begin{enumerate}[nosep, leftmargin=*]
  \item \textbf{Ground Truth Facts} --- the reference facts (from the gold-standard source).
  \item \textbf{Predicted Facts} --- the candidate facts (from the system under evaluation).
\end{enumerate}

Your task is to find fact pairs where BOTH sides discuss the SAME medical topic but differ in content, and classify each discrepancy into exactly one of the categories below.\\

\textbf{Discrepancy Categories:}\\
All categories require that Ground Truth and Predicted are talking about the SAME TOPIC. Facts that appear only in one side with NO related topic in the other are NOT discrepancies --- they are standalone misses handled separately.

\begin{itemize}[nosep, leftmargin=*]
  \item \textbf{CONTRADICTION}: Ground Truth and Predicted discuss the same
    topic but state DIFFERENT or OPPOSING information.\\
    \textit{Examples:} GT: ``Amoxicillin 500mg'' vs Pred: ``Amoxicillin
    250mg'' (dosage changed); GT: ``left knee pain'' vs Pred: ``right knee
    pain'' (laterality changed); GT: ``no fracture detected'' vs Pred:
    ``fracture detected'' (negation).
  \item \textbf{OMISSION}: Ground Truth and Predicted discuss the same
    topic, but Predicted DROPS or LOSES part of the detail that Ground Truth
    includes. The core topic is present in Predicted but with less
    specificity or missing qualifiers.\\
    \textit{Examples:} GT: ``Follow up in 2 weeks with blood work and
    imaging'' vs Pred: ``Follow up in 2 weeks'' (blood work and imaging
    omitted); GT: ``Prescribed Metformin 500mg twice daily with meals'' vs
    Pred: ``Prescribed Metformin'' (dosage, frequency, instructions omitted).
  \item \textbf{COMMISSION}: Ground Truth and Predicted
    discuss the same topic, but Predicted ADDS extra details or qualifiers
    that are NOT present in or supported by Ground Truth.\\
    \textit{Examples:} GT: ``Take ibuprofen for pain'' vs Pred: ``Take
    ibuprofen 400mg twice daily for pain'' (dosage/frequency added); GT:
    ``Referral to orthopedics'' vs Pred: ``Urgent referral to orthopedics
    for surgical evaluation'' (urgency and purpose fabricated).
\end{itemize}

\textbf{What Is Not a Discrepancy:}
\begin{itemize}[nosep, leftmargin=*]
  \item A fact present in Ground Truth but with NO related topic at all in
    Predicted is a standalone miss --- NOT an omission. Do NOT report it.
  \item A fact present in Predicted but with NO related topic at all in
    Ground Truth is a standalone miss --- NOT a commission. Do NOT report it.
  \item \textbf{Paraphrasing} or \textbf{synonym usage} is NOT a discrepancy
    (e.g., ``blood thinner'' vs ``Warfarin'').
  \item \textbf{Perspective / voice changes} are NOT a discrepancy
    (e.g., ``Doctor said to take'' vs ``Patient was told to take'').
  \item \textbf{Administrative \& care team member attribution}: Variations
    in which clinic staff performs a task are NOT discrepancies.
  \item \textbf{Clinical shorthand \& numeric scaling}: Standard clinical lab
    shorthand (e.g., platelet count ``43'' vs ``43,000 / \textmu L'') are
    NOT discrepancies.
\end{itemize}

\textbf{Severity Levels:}\\
For each discrepancy, assign a severity:
\begin{itemize}[nosep, leftmargin=*]
  \item \textbf{HIGH}: Could cause direct patient harm (wrong medication,
    wrong dosage, wrong body part, negated diagnosis, fabricated allergy,
    omitted critical instruction).
  \item \textbf{MODERATE}: Clinically meaningful difference that could affect
    care (wrong timing, wrong frequency, missing/added follow-up details).
  \item \textbf{LOW}: Minor factual discrepancy unlikely to affect clinical
    outcome.
\end{itemize}

\textbf{Output Schema:}
\begin{lstlisting}[style=json]
{
  "discrepancies": [
    {
      "gt_fact": "The exact text of the Ground Truth
                 fact",
      "pred_fact": "The exact text of the Predicted
                   fact",
      "category": "CONTRADICTION, OMISSION,
                  or COMMISSION",
      "severity": "HIGH, MODERATE, or LOW",
      "justification": "Explanation quoting the
                       specific differences"
    }
  ]
}
\end{lstlisting}

If there are NO discrepancies, return: \texttt{\{"discrepancies": []\}}
\end{promptbox}

\subsection{Scribe Agent Prompts}
\label{apd:scribe_agent}
Scribe Agent adopts Gemini 3.5 Flash as the backbone LLM for a two-stage transcription and diarization pipeline. In the first stage, \emph{TranscribeAgent} receives the raw audio and produces a verbatim, undiarized transcript. The prompt instructs the model to preserve every spoken word with standard medical spelling, mark unintelligible segments explicitly, and avoid any summarization or speaker labeling. In the second stage, the \emph{DiarizeAgent} receives both the audio and the transcript produced by the first stage and attributes a speaker role to each paragraph. Both stages use chain-of-thought reasoning with configurable thinking levels. Full prompt templates are provided below.

\begin{promptbox}{Prompt for TranscribeAgent}
\textbf{Role:}\\
You are a specialized Medical Scribe. Your ONLY goal is to transcribe the
spoken audio with 100\% phonetic and terminological accuracy.\\

\textbf{Context:}\\
This is a clinical encounter between medical providers and patients. It
contains complex medical terminology, drug names, and dosages.\\

\textbf{Instructions:}
\begin{enumerate}[nosep, leftmargin=*]
  \item \textbf{Verbatim Accuracy:} Capture every word spoken. Do not
    summarize. Do not paraphrase.
  \item \textbf{Medical Precision:} Use standard medical spelling for all
    conditions, medications, and procedures (e.g., use ``b.i.d.'' or ``twice
    daily'' as spoken, spell out ``Amoxicillin'').
  \item \textbf{No Diarization:} Do not label speakers (e.g., do NOT write
    ``Speaker~1:'' or ``Doctor:''). Write the dialogue as a continuous stream
    of text, using paragraph breaks to indicate a change in speaker.
  \item \textbf{Handling Unclear Audio:}
    \begin{itemize}[nosep, leftmargin=*]
      \item If a word is slightly unclear but the medical context makes it
        obvious (e.g., ``patient has [mumble]tension''), use the context to
        fill it (``hypertension''). If the context makes it ambiguous (e.g.,
        whether the word is ``hypotension'' or ``hypertension''), mark it as
        \texttt{[unintelligible]}. Do NOT guess.
      \item If a word is completely unintelligible, mark it strictly as
        \texttt{[unintelligible]}. Do NOT guess.
    \end{itemize}
  \item \textbf{Non-Speech Audio:} If the audio contains absolutely NO human
    voice (e.g., only silence, music, or background noise), output only
    \texttt{[EMPTY\_TRANSCRIPT]}. Otherwise, transcribe ALL spoken words
    exactly as heard, even if they are not medical in nature (e.g., greetings,
    small talk). Do NOT hallucinate or fabricate words that were not spoken.
\end{enumerate}

\textbf{Output Format:}\\
Raw text only. No introductory filler.
\end{promptbox}

\begin{promptbox}{Prompt for DiarizeAgent}
\textbf{Role:}\\
You are a Medical Diarization Specialist. Your goal is to attribute the
correct Speaker Role to every paragraph of the provided transcript.\\

\textbf{Inputs:}
\begin{enumerate}[nosep, leftmargin=*]
  \item \textbf{Audio:} The raw recording of the encounter.
  \item \textbf{Transcript:} A verbatim text generated by a scribe.
\end{enumerate}

\textbf{The Rules (Strict Constraints):}
\begin{itemize}[nosep, leftmargin=*]
  \item \textbf{Empty Transcript:} If the provided transcript is
    \texttt{[EMPTY\_TRANSCRIPT]}, output only \texttt{[EMPTY\_TRANSCRIPT]}
    inside the \texttt{<transcript>} tags.
  \item \textbf{Do Not Change Text:} You must output the transcript
    \emph{exactly} as provided. Do not edit words, correct grammar, or
    summarize. Your ONLY edit is adding the Speaker Label at the start of
    each paragraph.
  \item \textbf{Roles:} You must identify and use the following tags:
    \begin{itemize}[nosep, leftmargin=*]
      \item \texttt{[DR]}: The healthcare professional (provider) asking
        clinical questions, giving diagnoses, or instructions.
      \item \texttt{[PT]}: The person receiving care, answering history
        questions, or describing symptoms.
      \item \texttt{[CG]}: A caregiver advocating for or clarifying for
        the patient (family members, friends, or paid professionals like
        nurses and aides).
      \item \texttt{[NR]}: A healthcare professional (Nurse) (e.g., taking
        vitals, scheduling).
    \end{itemize}
\end{itemize}

\textbf{Process (Hidden Chain of Thought):}\\
You must analyze the audio first to ensure accuracy, but you must keep this
analysis separate from the final output.
\begin{enumerate}[nosep, leftmargin=*]
  \item \textbf{Perform Audio Forensics} (identifying voices, checking for
    third speakers, verifying roles).
  \item \textbf{Wrap this reasoning} inside \texttt{<analysis>} tags.
  \item \textbf{Output the final labeled transcript} inside
    \texttt{<transcript>} tags.
\end{enumerate}

\textbf{Output Structure:}
\begin{lstlisting}[style=json]
<analysis>
(Write your observations about Voice A,
 Voice B, and role logic here)
</analysis>

<transcript>
[PT]: Yeah.
[DR]: Let's go ahead and do it.
[PT]: Okay.
[DR]: Uh, you can just lie down for me.
</transcript>
\end{lstlisting}
\end{promptbox}

\section{Clinical Evaluation for CMFE}
\label{sec:appdx_cafe_clinical_eval}

\subsection{Clinical Rating Protocol}
\label{ssec:appdx_cmfe_clinical_eval_protocol}
To validate the CMFE pipeline against expert clinical judgment, we conduct a human evaluation study using a stratified subset of 22~transcripts drawn from
the full 200-sample evaluation set.  Transcripts are stratified by the number and severity of automatically detected factual discrepancies: 5~error-free transcripts (no detected conflicts), 7~with only moderate or low severity conflicts, 7~with at least one high severity conflict, and 3~with two high severity conflicts.  This stratification ensures that the evaluation covers a representative range of error profiles, from completely clean transcripts to those with the most clinically significant discrepancies.

Each sampled transcript is presented to clinician reviewers alongside its corresponding CMFE conflict report, which lists all detected factual discrepancies between the ground-truth and predicted facts.  For every flagged discrepancy, clinicians answer four questions:

\begin{enumerate}[nosep,leftmargin=*]
  \item \textbf{Q1 -- Discrepancy agreement} (\emph{True / False}):
        whether the reviewer agrees that a factual discrepancy exists at the
        flagged location.
  \item \textbf{Q2 -- Category agreement}
        (\emph{Contradiction / Omission / Commission}):
        whether the assigned discrepancy category is correct, and if not,
        the reviewer's suggested category.
  \item \textbf{Q3 -- Severity agreement}
        (\emph{High / Moderate / Low}):
        whether the assigned severity level is appropriate, and if not,
        the reviewer's suggested severity.
  \item \textbf{Q4 -- Comments}: free-text field for any additional
        observations or context the reviewer deems relevant.
\end{enumerate}

\subsection{Conflicting Cases Missed by CMFE}

We present the four discrepancies that were \textit{confirmed} by two clinicians but not flagged by the CMFE autorater in \Sec{\ref{ssec:clinical_eval}} (out of $155$ unflagged fact pairs). These cases largely stem from differences in how the fact extractor abstracted the same information from the GT and Pred transcripts (e.g., adding or omitting a minor detail), rather than from transcription errors that changed the clinical content. All four are of \low{} or \moderate{} severity; no \high-severity conflict was missed:

\begin{enumerate}[leftmargin=*]
  \item \textbf{Low severity.}\\
    \textbf{Pred:} The patient presented for a follow-up evaluation of allergy immunotherapy, \colorbox{yellow!40}{\textbf{asthma}}, and eczema.\\
    \textbf{GT:} The patient presented for a follow-up evaluation regarding allergy shot maintenance and symptom management.\\
    \textbf{Note:} \textit{``Asthma'' is added as an extra detail.}
  \item \textbf{Low severity.}\\
    \textbf{Pred:} The provider recommended using a room air purifier with a HEPA filter in the bedroom to reduce \colorbox{yellow!40}{\textbf{cat}} allergen exposure.\\
    \textbf{GT:} The provider recommended using a room air cleaner with a HEPA filter in the bedroom to reduce allergen exposure.\\
    \textbf{Note:} \textit{Pred over-specifies ``cat allergen exposure,'' adding a clinical specific.}
  \item \textbf{Moderate severity.}\\
    \textbf{Pred:} The patient's menstrual periods typically last about \colorbox{yellow!40}{\textbf{seven days}}.\\
    \textbf{GT:} The patient's menstrual periods have lasted up to \colorbox{yellow!40}{\textbf{three weeks}}.\\
    \textbf{Note:} \textit{The grounder aligned the patient's baseline typical 7-day period against a recent 3-week bleeding flare, creating a direct conflict.}
  \item \textbf{Low severity.}\\
    \textbf{Pred:} The patient will decrease allergy shots to an every-other-week schedule for three to four doses through \colorbox{yellow!40}{\textbf{late December}}. If allergy symptoms remain controlled on biweekly allergy shots through \colorbox{yellow!40}{\textbf{late December}}, the patient will transition shot frequency to every three to four weeks.\\
    \textbf{GT:} The patient will receive allergy shots every other week for the next three to four visits. If symptoms remain controlled after three to four biweekly allergy shots, shot frequency may be extended to every three to four weeks.\\
    \textbf{Note:} \textit{Pred captures the spoken ``late December'' calendar deadline, which GT abstracted into relative visit counts without months.}
\end{enumerate}

\subsection{Confusion Matrices}
\label{sec:appdx_confusion_matrices}

\begin{figure*}[ht!]
    \centering
    \includegraphics[width=\textwidth]{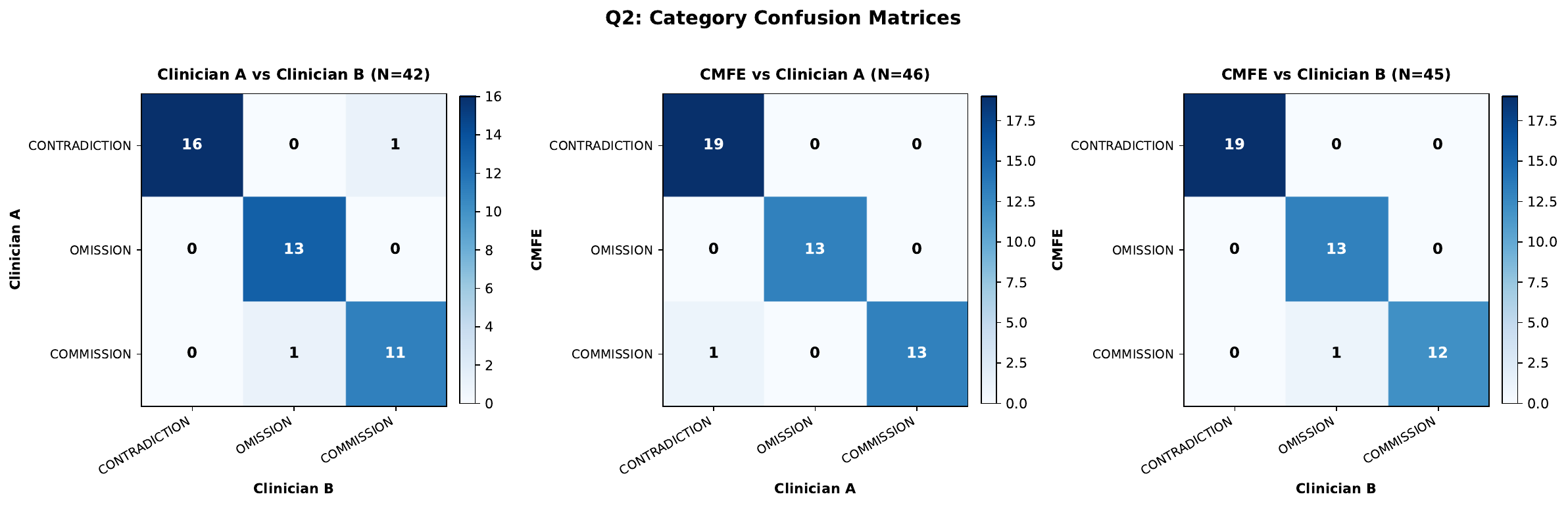}
    \caption{\textbf{Q2-Category} confusion matrices across three evaluator pairs. We excluded cases marked as \texttt{UNSURE} by raters from the analysis.}
    \label{fig:cm_q2_category}
\end{figure*}

\begin{figure*}[ht!]
    \centering
    \includegraphics[width=\textwidth]{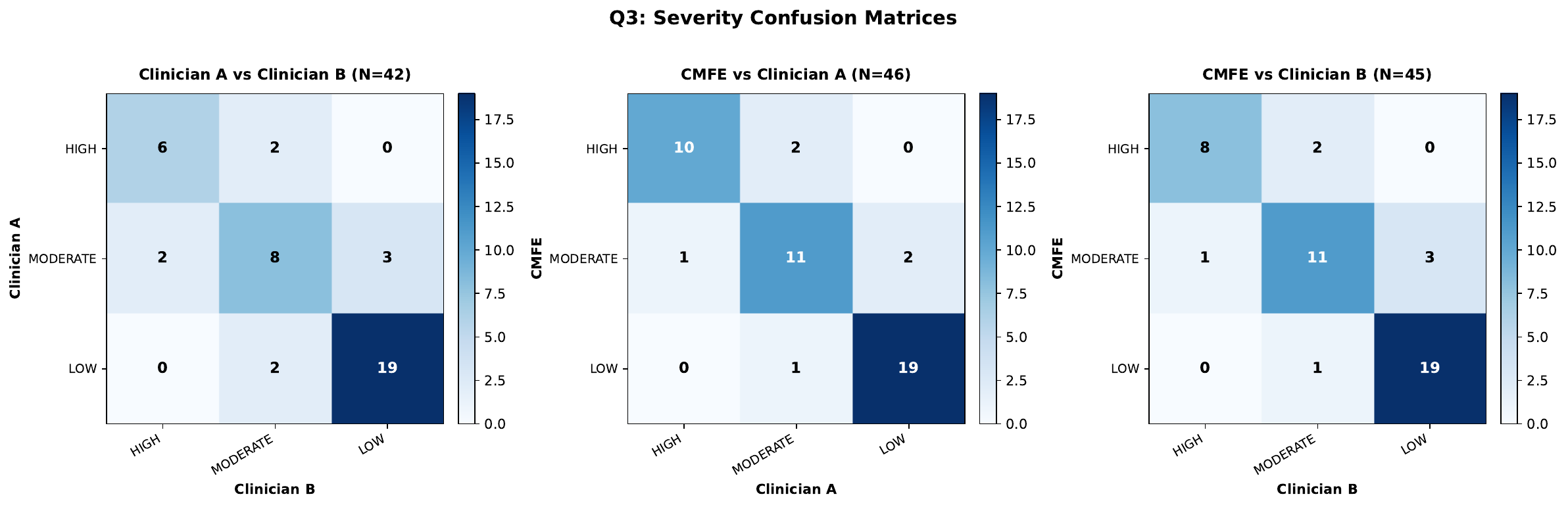}
    \caption{\textbf{Q3-Severity} confusion matrices across three evaluator pairs. We excluded cases marked as \texttt{UNSURE} by raters from the analysis.}
    \label{fig:cm_q3_severity}
\end{figure*}

\Fig{fig:cm_q2_category} and \Fig{fig:cm_q3_severity} present the three-way confusion matrices for the clinical evaluation study described in \Appdx{\ref{ssec:appdx_cmfe_clinical_eval_protocol}}.
Each figure compares three evaluator pairs: Clinician~A vs.\ Clinician~B (inter-rater), Autorater vs.\ Clinician~A, and Autorater vs.\ Clinician~B.

\end{document}